\documentclass[pmlr,twocolumn,10pt]{jmlr}

\usepackage{booktabs}
\usepackage{float}
\newcommand{\added}[1]{#1} 
\usepackage{siunitx}
\usepackage[switch]{lineno}
\usepackage{tikz}
\usetikzlibrary{arrows.meta,positioning}

\jmlrvolume{LEAVE UNSET}
\jmlryear{2027}
\jmlrsubmitted{LEAVE UNSET}
\jmlrpublished{LEAVE UNSET}
\jmlrworkshop{Conference on Health, Inference, and Learning (CHIL) 2027}

\newcommand{\PRR}{\textsc{prr}}

\newcommand{\BCPNN}{\textsc{bcpnn}}
\newcommand{\EBGM}{\textsc{ebgm}}
\newcommand{\FAERS}{\textsc{faers}}
\newcommand{\ASH}{\textsc{ash}}
\newcommand{\AUC}{\textsc{auc}}
\newcommand{\ROC}{\textsc{roc}}
\newcommand{\feat}[1]{\textit{#1}}
\newcommand{\cbl}{\feat{confirmed\_by\_label}}
\newcommand{\ley}{\feat{label\_effective\_year}}
\newcommand{\eg}{\textit{e.g.}}

\title[Emergent-Signal Detection and Novel-Candidate Generation]{Emergent-Signal Detection and Novel-Candidate Generation for Pharmacovigilance}

\author{%
\Name{Mehdi Sadeqi} \Email{mehdi.sadeqi@veeva.com}\\
\addr Veeva Systems
}

\begin{document}

\maketitle

\begin{abstract}
Machine learning (ML) signal detection for pharmacovigilance is
typically evaluated using features computed from each drug--event
pair's complete reporting history, including reports filed
\emph{after} the pair was confirmed on the drug's label.
We argue this standard practice introduces systematic noise:
post-confirmation reports inflate count-based features
while diluting disproportionality ratios, biasing
comparisons between the two method families in
opposite directions.
To address this, we introduce \emph{pre-confirmation evaluation}:
all tabular features are computed exclusively from reports filed
before each pair's label-effective year.
A two-branch model (768-dimensional BGE text embeddings + 69
tabular features, late-fused by averaging), trained
and evaluated under this protocol on 0.94 million \FAERS{} pairs
(2012--2025) with strict temporal validation, achieves
\ROC-\AUC{} $0.931\pm0.005$ (three seeds), matching or slightly
exceeding the same architecture trained on untruncated features (on
the 239,158 test pairs both protocols share: $0.931\pm0.005$ versus
$0.926\pm0.002$, Recall@10\% $0.761$ versus $0.716$).
The model detects \emph{emerging} signals at $27$--$33\times$ the
recall of four standard disproportionality methods (\PRR, \ASH,
\BCPNN, NB-\EBGM) at matched review workload on DailyMed-verified
genuinely emergent ground truth ($44$--$49\times$ on the broader
proxy population).
Does combining the ML score with a disproportionality
statistic improve further? Across six
combination strategies, four disproportionality methods, and three
random seeds, \textbf{no combination strategy improves on the ML
score alone} in any of 36 strategy-method-seed comparisons.
Retraining without any disproportionality feature leaves accuracy
unchanged and combination still never helps, ruling out feature
overlap as an explanation.
The same model also flags novel signal candidates among unconfirmed
pairs; the flagged set is strongly enriched for confirmed signals
(41.2\% versus 1.5\% of unflagged pairs, seed 42), but independent
validation of the candidates is left to future work.
\end{abstract}

\paragraph*{Data and Code Availability}
This work uses the FDA Adverse Event Reporting System (FAERS,
2012Q1--2025Q4), a public dataset available from
\url{https://www.fda.gov/}, and the public openFDA and DailyMed APIs
for FDA label resolution and label-version history. No private or
patient-identifiable data are used. Analysis code is not being made
publicly available for proprietary reasons. Substantial
methodological detail (architecture, training objective,
hyperparameters, and the tabular feature groups) is provided in
Section~\ref{sec:model} to support reimplementation.

\paragraph*{Institutional Review Board (IRB)}
This study uses only publicly available, de-identified spontaneous
adverse-event reports (FAERS) and does not constitute human subjects
research. The research does not require IRB approval.

\section{Introduction}
\label{sec:intro}

Machine learning (ML) signal detection on \FAERS{} can be framed as a
single classifier ranking drug--event pairs by confirmation
probability. This framing misses two capabilities that matter in
practice:
detecting signals that are still emerging and flagging candidate
signals among the large pool of unconfirmed pairs.

\begin{figure}[t]
\centering
\resizebox{\columnwidth}{!}{%
\begin{tikzpicture}[
  box/.style={draw, rounded corners, align=center, font=\small, minimum width=3.6cm, minimum height=0.9cm},
  arr/.style={-{Stealth[length=2mm]}, thick}
]
\node[box, fill=gray!15] (model) {Single trained classifier\\(embedding + tabular branches)};
\node[box, below left=1.1cm and -0.2cm of model] (est) {Established-signal\\ranking\\(Section~\ref{sec:preconfirm})};
\node[box, below=1.1cm of model] (emerg) {Emergent-signal\\detection\\(Section~\ref{sec:emergent})};
\node[box, below right=1.1cm and -0.2cm of model] (novel) {Novel-candidate\\generation\\(Section~\ref{sec:novel})};
\draw[arr] (model) -- (est);
\draw[arr] (model) -- (emerg);
\draw[arr] (model) -- (novel);
\end{tikzpicture}}
\caption{One trained classifier supports three detection tasks,
differing in target population and evaluation protocol rather than
in model or mechanism.}
\label{fig:overview}
\end{figure}
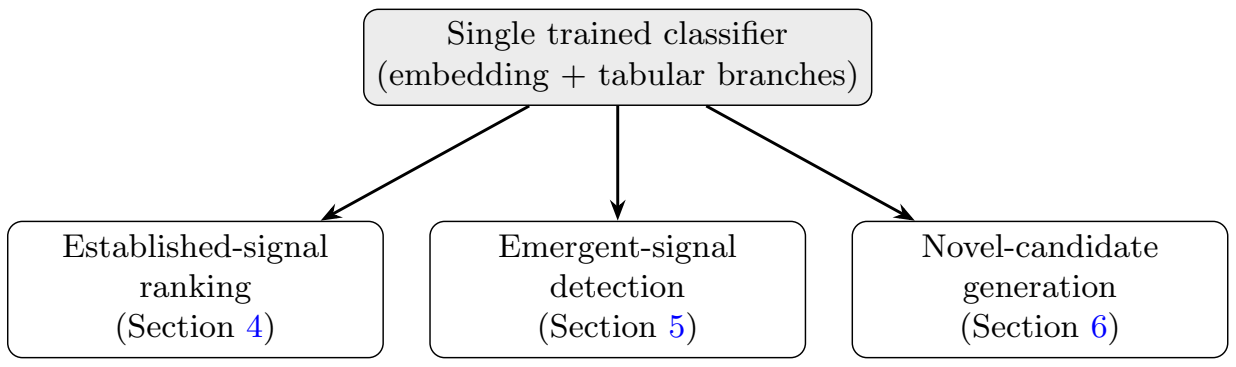

We use a two-branch model (text embeddings and tabular features,
late-fused by averaging; Section~\ref{sec:model},
Figure~\ref{fig:overview}) and make four contributions:
a pre-confirmation feature-computation protocol that removes a
previously unrecognized source of evaluation noise
(Section~\ref{sec:preconfirm}), achieving \ROC-\AUC{}
$0.931\pm0.005$; emergent-signal detection with a rigorous test of
whether combining ML with disproportionality helps
(Section~\ref{sec:emergent}); and a retraining control showing the
combination failure is not explained by feature overlap
(Section~\ref{sec:mechanism}, Appendix~\ref{app:clean}).

Earlier detection of emerging signals has direct patient-safety
implications: at matched review capacity, this model recovers
substantially more genuine signals than any
disproportionality-based ranking.

\textbf{Contributions.}
\begin{enumerate}
  \item \emph{Pre-confirmation evaluation methodology.}
    We identify a previously unrecognized source of noise in
    standard \FAERS{} evaluations: post-confirmation reports inflate
    count-based ML features while diluting disproportionality ratios,
    biasing comparisons between the two method families in opposite
    directions.
    We introduce pre-confirmation feature computation -- restricting
    all tabular features to reports filed before each pair's
    label-effective year -- and show that a model trained under this protocol
    is at least as accurate: on shared test pairs, \ROC-\AUC{}
    $0.931\pm0.005$ versus $0.926\pm0.002$ for untruncated features,
    with a larger gain at the top of the ranking
    (Recall@10\% $+0.045\pm0.016$, Section~\ref{sec:preconfirm}).
  \item \emph{Emergent-signal detection.}
    Under pre-confirmation evaluation, the model achieves
    $27$--$33\times$ higher recall than four standard
    disproportionality methods (\PRR, \ASH, \BCPNN, NB-\EBGM) at
    matched candidate-set size on DailyMed-verified genuinely
    emergent pairs ($44$--$49\times$ on the broader proxy
    population), consistent across methods and three random seeds
    (Section~\ref{sec:emergent}).
  \item \emph{Combination-strategy verification.}
    Across six combination strategies, four disproportionality
    methods, and three seeds, no combination improves on the ML
    score alone.
    Removing disproportionality from the model's inputs leaves accuracy
    unchanged and combination still fails
    (Section~\ref{sec:mechanism}, Appendix~\ref{app:clean},
    standard features).
  \item \emph{Novel-candidate generation.}
    The same model flags novel signal candidates among
    unconfirmed pairs. The flagged set is strongly enriched for
    confirmed signals, and independent validation is future work
    (Section~\ref{sec:novel}).
\end{enumerate}

\section{Related Work}
\label{sec:related}

Disproportionality methods -- \PRR{} \citep{evans2001}, \BCPNN{}
\citep{bate1998,noren2006}, \EBGM{} \citep{dumouchel1999}, and
\ASH{} \citep{stephens2017} -- compare observed and expected co-reporting frequencies
(see \citealt{bate2009} for a review) and remain the backbone of
regulatory signal detection. \added{ML classifiers have been applied to \FAERS{} signal
detection \citep{harpaz2013}, but prior work typically
evaluates on a static test set without controlling for
post-confirmation reporting dynamics, and does not
test whether the ML score and disproportionality
statistics provide complementary or redundant information.} Positive-unlabeled (PU) learning \citep{kiryo2017} is natural
here, since unconfirmed pairs are unlabeled rather than known
negatives. A PU-style framing did not outperform closed-world
cross-entropy in our setting (Appendix~\ref{app:training}). We
report validation attempts and negative results openly, in the spirit
of the READUS-PV guideline \citep{fusaroli2024readuspv}. \added{We follow its reporting principles where applicable.}

\textbf{Related ML architectures for signal detection.}
\citet{cami2011} used network features to predict future ADRs,
an early ML approach at a different granularity. Closest to
our architecture is HARE/T-HARE \citep{hare2023}, a network
representation learning approach that uses drug--outcome co-occurrence
and MedDRA-style hierarchical structure. It is validated against
external reference sets (EU-ADR, OMOP) rather than trained against FDA
label confirmation, and does not combine its score with
disproportionality evidence. \citet{schotland2021} address the
cold-start case (newly approved drugs with no report history) with a
classical ensemble at comparator-aggregated granularity,
complementary to our pair-level model. \citet{jeong2018} predict
adverse drug reactions from EHR-based detection algorithms rather
than \FAERS{} disproportionality statistics, and \citet{ji2022}
substitute a network-derived prior into the information-component
formula, a mechanism distinct from gating or blending. \added{To our knowledge, none evaluates under a pre-confirmation
protocol, tests whether combining its score with a
disproportionality statistic improves at matched workload,
or investigates why such combinations fail
(Section~\ref{sec:mechanism}).}

\section{Model and Data}
\label{sec:model}

We use FAERS 2012--2025 (0.94 million drug--event pairs after deduplication,
$N_\text{pair}\ge10$ filtering, and per-year stratified
sampling), split temporally by each pair's earliest FDA receipt year
(train $\le2019$, validation $2020$, test $2021$--$2025$;
each pair appears in exactly one split;
test set $n=239{,}158$, 10{,}662 confirmed pairs).
Confirmation labels are intentionally forward-looking: a training
pair first reported in 2018 but confirmed on the label in 2023 is
labeled $\cbl{=}1$ and its features are truncated to
pre-2023 reports, so the model learns what eventual confirmation
looks like from early evidence. The temporal split prevents
future \emph{pairs} from entering training; pre-confirmation
evaluation (below) prevents future \emph{reporting dynamics}
from entering features.

\textbf{Data processing.} The data are the quarterly \FAERS{} files
from 2012Q1 to 2025Q4. Cases are deduplicated globally across all
quarters by case identifier, keeping for each case the report with
the latest FDA receipt date (ties broken by highest report
identifier); ages outside 1--120 years are excluded and drug roles
are restricted to primary and secondary suspect drugs. A drug--event
pair is a drug ingredient name together with a MedDRA preferred
term; individual case reports are aggregated into one row per pair,
and $N_\text{pair}$ is the number of deduplicated cases in
which the two are co-reported. The extraction yields 2.82 million
pairs, of which 1.08 million have $N_\text{pair}\ge10$ after
truncation (1.09 million on the standard, i.e.\ untruncated,
features). Because \FAERS{}
submission volume grows over time, an equal-per-year stratified
sample prevents recent years from dominating the training set. The
sample is capped at
$\lfloor1{,}500{,}000/14\rfloor{=}107{,}142$ pairs per year (years
with fewer pairs taken in full), giving the 0.94 million pairs
analysed (942{,}217 pre-confirmation; 947{,}434 standard).

Label information comes from the openFDA \texttt{drug/label}
endpoint. A pair is \emph{confirmed} ($\cbl{=}1$) when the adverse
event's MedDRA preferred term appears in the text of the drug's FDA
label, after a name-normalization pass (dose and
manufacturer-suffix stripping, combination-product splitting,
RxNorm lookup to resolve synonyms). The label effective year ($\ley$) is the
effective year of the label version retrieved. Because openFDA
returns only the current label, $\ley$ is an upper bound on the
year the event first appeared on the label. DailyMed
label-version histories are used only to date first appearance for
the verification subset of Section~\ref{sec:emergent}.

\textbf{Pre-confirmation feature computation.}
In a departure from standard practice,
all pair-level tabular features are computed
exclusively from reports filed \emph{before} each pair's
label-effective year ($\ley$, defined above). No feature therefore
reflects post-confirmation reporting dynamics, a source of noise
we characterize in Section~\ref{sec:preconfirm}. The embedding branch (drug name and
adverse-event text) is unaffected by this truncation: its input is
the pair's identity, not its reporting history. We call this \emph{pre-confirmation evaluation}
(Section~\ref{sec:preconfirm}).
Unconfirmed pairs ($\cbl{=}0$) have $\ley$ undefined and are
unaffected: their features are computed from their full
reporting history, since there is no confirmation event to
contaminate them.

The minimum pair-count threshold ($N_\text{pair}\ge10$) is a
data-quality floor: below it, reporting rate, temporal trajectory and
demographic composition are not meaningfully computable, so the
filter excludes sparse pairs. Under pre-confirmation evaluation it
also excludes 24.6\% of the confirmed test pairs
(Section~\ref{sec:preconfirm}), so our conclusions apply to pairs with
at least 10 reports (Limitation~1). Removing it ($N_\text{pair}\ge1$, all 2.8M pairs)
with the same forced temporal split leaves all primary results
intact (pre-confirmation \ROC-\AUC{} $0.933$ versus $0.909$
untruncated, each on its own test set, see
Section~\ref{sec:preconfirm}). No ``confirmed negative'' class exists
in spontaneous-reporting data, so we treat unconfirmed pairs
($\cbl{=}0$) as negatives during training, as is standard. A
training-strategy ablation (Appendix~\ref{app:training}) finds that
a PU-style framing does not improve on closed-world cross-entropy,
evidence that this choice is not a meaningful source of bias at the
observed contamination rate (4.5\% of test pairs are eventually
confirmed). Our primary metrics, Recall@$K$ and Precision@$K$, count
confirmed pairs recovered in the top-$K$ ranked list, so they depend
only on the confirmed labels being correct, not on every unconfirmed
pair being a true negative; the 4.5\% contamination rate therefore
affects only the denominator of Precision@$K$ (inflating it slightly),
not the core ranking evaluation.
The tabular branch uses 67 engineered features plus two
log-EB05 features appended at runtime (69 total), spanning five
groups:
disproportionality statistics (\PRR, \EBGM{}-family, \BCPNN's
information component), demographic composition, temporal reporting
pattern, dechallenge/rechallenge documentation, and suspect-drug
polypharmacy and indication diversity -- the specific features referenced in
Table~\ref{tab:mechanism} (\eg{} $\text{EB05}_\text{ash}$,
$\log N_\text{event}$) are drawn from the first three groups.

\textbf{Measurement-timing confound.} A pair confirmed recently is
also recently and disproportionately reported, partly from genuinely
elevated pre-confirmation reporting and partly from post-confirmation
dynamics that have not yet settled. To limit it we also report a
\emph{fair-cutoff} evaluation, which restricts the positive class to
\emph{fair positives} -- confirmed pairs whose label has been stable
for at least one year, yielding 773 fair positives ($n=229{,}269$
eligible pairs at $\ley\le2022$). Pre-confirmation evaluation
(Section~\ref{sec:preconfirm}) mitigates the confound by construction;
we use the fair-cutoff subset only as an additional comparison in
Section~\ref{sec:overlap} (computed on the standard untruncated runs,
an exception to the pre-confirmation protocol noted below).

The base classifier is two independently-trained feed-forward
networks -- an embedding branch (768-dimensional BGE sentence
embedding \citep{xiao2023bge} of the template
``A patient took \{drug\} and experienced \{event\}'',
$768\to256\to64\to32\to1$) and a tabular branch
($69\to128\to64\to32\to1$) -- combined by simple averaging,
$\hat{y}=(\hat{y}_\text{emb}+\hat{y}_\text{tab})/2$, with no shared
hidden layer between branches. This late-fusion design keeps the tabular branch's 69 features
isolated from the embedding branch's 768 dimensions, so the
feature-level analysis (SHAP, permutation importance) in
Section~\ref{sec:mechanism} can be computed on the tabular branch
alone without diluting attribution. We do not decompose individual
predictions into per-branch contributions. Both networks
are trained independently with Adam ($\eta{=}2\times10^{-4}$,
gradient clipping norm 1.0, batch size 2048) using weighted binary
cross-entropy treating unconfirmed pairs as true negatives, with a
positive-weight schedule decreasing linearly from $w^+{=}13.0$
(epoch 1) to $w^+{=}3.0$ (epoch 300),
\[
w(e) = \max\!\left(w^+_\text{final},\ w^+_\text{init} +
\frac{w^+_\text{final}-w^+_\text{init}}{T-1}\cdot e\right),
\]
where $w^+_\text{init}{=}13.0$, $w^+_\text{final}{=}3.0$,
$T{=}300$ is the total scheduled epoch budget, and $e\in\{0,\ldots,
T{-}1\}$ is the (zero-indexed) epoch counter, so $w(0){=}13.0$ and
$w(T{-}1){=}3.0$ exactly, preventing early collapse toward the majority class.
Early stopping monitors $F_{\beta=2}$ of Precision@10\%/Recall@20\% on the
validation set (patience 30 epochs; training stopped at epochs 218, 175 and 92 for
the three pre-confirmation seeds and 89, 133 and 134 for Standard, of
300); $\beta{=}2$ weights recall over precision, since a missed
emerging signal is costlier than an extra false positive sent to
review. Post-training, scores are calibrated by isotonic
regression fitted on a random 20\% stratified subset of the training
split (rows that were also used to train the networks).

\ASH{} (Adaptive SHrinkage) differs from the other three
disproportionality methods by shrinking a covariate-adjusted
residual (ridge regression, $\alpha{=}1.0$) rather than the raw
observed/expected ratio, which is why its numbers in later tables
are not simply a rescaled version of \PRR's.

\section{Pre-Confirmation Evaluation}
\label{sec:preconfirm}

Standard \FAERS{} evaluation computes features from each pair's
complete 2012--2025 reporting history, including reports filed after
the pair was confirmed on the drug's label. We identify two problems with this practice.

\textbf{The problem: asymmetric post-confirmation noise.}
After a drug--event pair is confirmed on-label, two reporting
dynamics change simultaneously. First, \emph{routine reports} accumulate: once an association is
on the label, reporting rates for that pair typically increase
(stimulated reporting \citep{hauben2009}), inflating the pair's
report count ($N_\text{pair}$) without carrying new pharmacological
information. Second, these routine reports are clinically expected
rather than anomalous, so they \emph{dilute} the
observed-to-expected ratio that disproportionality methods measure.
We expect the net effect to be asymmetric: ML count-based features
($\log N_\text{pair}$, $\log N_\text{event}$) are inflated by
noise, while disproportionality ratios (\PRR, \EBGM) are pushed
\emph{toward} the null. Neither direction reflects the pair's
pre-confirmation detectability -- the quantity prospective detection
must predict.

\textbf{Pre-confirmation feature computation.}
We compute all pair-level tabular features using only reports filed
before each pair's $\ley$ (the effective year of the drug's FDA
label, an upper bound on the year the event first appeared on it).
This is operationally simple:
the extraction pipeline applies a per-pair date filter at
aggregation time. Every confirmed pair's features then reflect
only pre-confirmation evidence; unconfirmed pairs and the
embedding branch (drug and adverse-event names, with no temporal
content) are unaffected.

\textbf{Validation: accuracy preserved, ranking improved.}
Table~\ref{tab:preconfirm} compares the identical architecture
trained on pre-confirmation versus standard (untruncated) features.
The two protocols' test sets differ: the pre-confirmation set
(239,158 pairs, 10,662 confirmed) lacks 3,484 of the Standard set's
14,146 confirmed pairs (24.6\%), those with fewer than 10
pre-confirmation reports, while both contain the same 228,496
unconfirmed pairs. We therefore evaluate both models on the 239,158
pairs they share (Table~\ref{tab:preconfirm}, ``shared pairs''
column). On these shared pairs, the pre-confirmation model's
\ROC-\AUC{} is $0.931\pm0.005$ versus $0.926\pm0.002$ for the
Standard model ($+0.005\pm0.005$, per seed $+0.002$, $+0.002$,
$+0.011$): the \ROC-\AUC{} difference is small relative to seed
variability, but the gains at the top of the ranking are larger and
consistent in every seed (Recall@10\% $0.761$ versus $0.716$,
$+0.045\pm0.016$; Recall@20\% $0.907$ versus $0.889$,
$+0.018\pm0.001$). On each model's \emph{own} test set the
difference between pre-confirmation and standard appears larger
($+0.011$ \ROC-\AUC, $+0.088$ Recall@10\%, $+0.038$ Recall@20\%),
but roughly half of each own-test-set difference is attributable to
the 3,484 confirmed pairs absent from the pre-confirmation test set.
At $N_\text{pair}\ge1$ (same forced temporal split; training sets of
the same size) the shared-pair \ROC-\AUC{} difference is larger
($+0.019$, seed 42: $0.933$ versus $0.914$; Recall@10\% $0.772$
versus $0.710$), although those test sets also differ in a systematic
and a random component (Appendix~\ref{app:matched}). The consistent
improvement at the top of the ranking, where pharmacovigilance review
operates: pre-confirmation features do not hurt \ROC-\AUC{} and
meaningfully improve the recall that drives analyst workload
($+0.045$ Recall@10\% $\approx480$ additional confirmed pairs
recovered in the top decile of 239,158 pairs).

\begin{table}[t]
\centering
\floatconts
  {tab:preconfirm}%
  {\caption{Pre-confirmation vs.\ standard evaluation (mean $\pm$
  std over seeds 42, 123, 2025; $N_\text{pair}\ge10$; train
  $\le2019$, test $2021$--$2025$). \ROC-\AUC{} is of the
  isotonic-calibrated score; raw is the uncalibrated model score;
  gain over LR is raw model \ROC-\AUC{} minus a tabular logistic
  regression. The pre-confirmation test set (239,158 pairs, 10,662
  confirmed) lacks 3,484 of the Standard test set's 14,146 confirmed
  pairs; ``shared pairs'' evaluates the Standard model on the 239,158
  pairs both share (recomputed from saved predictions;
  Section~\ref{sec:preconfirm}).}}%
  {\small
  \resizebox{\columnwidth}{!}{%
  \begin{tabular}{lccc}
  \toprule
   & Standard & Standard, shared pairs & Pre-confirmation \\
  \midrule
  \ROC-\AUC     & 0.920 $\pm$ 0.002 & 0.926 $\pm$ 0.002 & \textbf{0.931 $\pm$ 0.005} \\
  Raw \ROC-\AUC & 0.921 $\pm$ 0.002 & n/a & 0.940 $\pm$ 0.001 \\
  Recall@10\%   & 0.673 $\pm$ 0.007 & 0.716 $\pm$ 0.005 & \textbf{0.761 $\pm$ 0.013} \\
  Recall@20\%   & 0.870 $\pm$ 0.005 & 0.889 $\pm$ 0.005 & \textbf{0.908 $\pm$ 0.004} \\
  Gain over LR  & +0.127 $\pm$ 0.002 & n/a & +0.115 $\pm$ 0.001 \\
  \bottomrule
  \end{tabular}}}
\end{table}

The gain over the logistic-regression baseline is slightly smaller
after truncation ($+0.115$ vs.\ $+0.127$). Pre-confirmation
truncation is applied only to pair-level features
($N_\text{pair}$, \PRR, demographics, temporal trajectory). Global
marginals ($N_\text{drug}$, $N_\text{event}$, $N_\text{total}$)
are unchanged, since post-confirmation reports affect only the
specific pair's count. The improvement is consistent with removing
noise rather than losing signal: the embedding branch, which uses
no reporting information, contributes $+0.115\pm0.001$ \ROC-\AUC{}
over the tabular baseline, and removing the 11 disproportionality
features entirely leaves accuracy unchanged
(Appendix~\ref{app:clean}).

All subsequent results in this paper -- emergent-signal detection,
combination-strategy verification, mechanism analysis -- use the
pre-confirmation model, with three noted exceptions: the
fair-cutoff comparison in Section~\ref{sec:overlap} (computed on the
standard runs), the training-strategy ablation in
Appendix~\ref{app:training} (which mainly uses standard features),
and the clean-ML retraining control in Appendix~\ref{app:clean}
(standard features). Our model's features therefore contain
\emph{less} information than those available to any method evaluated
in the standard setting.

\section{Emergent-Signal Detection}
\label{sec:emergent}

An \emph{emergent signal} is one with rising \FAERS{} report volume
that is not yet confirmed on the drug's label -- distinct from an
\emph{established signal} (already confirmed) and from a
\emph{novel candidate} (a model-flagged unconfirmed pair;
Section~\ref{sec:novel}). We use
$\cbl{=}1$ pairs with $\ley{}>2022$ (recently confirmed, i.e.\
recently emerging during the test window) as a proxy positive class,
since true real-time emergent-signal labels do not exist
retrospectively. Because $\ley$ is an upper bound on the true confirmation date,
the proxy includes pairs whose actual first-confirmation predates
2022 (a later label reissuance pushed $\ley$ past the cutoff). To assess contamination, we queried DailyMed for each drug's
label-version history. Of the 10,650 proxy-positive pairs, 4,852
(45.6\%) had a drug with an accessible DailyMed archive. For the
remainder, DailyMed had no version history for that drug name. Among
the 4,852 with archives, a first-appearance year could be determined
for 1,914 (by binary-searching label versions for the adverse-event
term); for the other 2,938 the term could not be located in any
archived version. Of the 1,914 classified pairs, 1,325 (69.2\%) were
established pairs misclassified by the proxy and 589 (30.8\%)
genuinely emergent. We report both the proxy-based and the
DailyMed-corrected results below.

\textbf{Proxy-based result.} At matched candidate-set size
($K=21{,}220$--$26{,}068$ across methods and seeds, set by each
method's own optimized threshold on the validation set),
\PRR, \ASH, \BCPNN, and NB-\EBGM{} alone recover $1.6$--$1.7\%$ of
emergent-proxy positives and ML alone recovers $76.6$--$76.9\%$
($\pm2.2$--$2.3$pp across seeds) -- a $44$--$49\times$ recall advantage
(Table~\ref{tab:emergalone}), consistent across the four methods.
Adding ML to each method through a rectangular gate raises
its recall $43$--$48\times$.

\textbf{DailyMed-corrected result.} On the 589 genuinely emergent
pairs identified above, ML recovers $73.2\%\pm2.7$pp at 10\%
workload versus $2.2$--$2.7\%$ for all four disproportionality
methods ($27$--$33\times$, three seeds). On the proxy population, \ASH{} slightly outperforms the other three
methods (Table~\ref{tab:emergalone}), but on the verified
genuinely-emergent population the four methods perform
indistinguishably (all recover $2.2$--$2.7\%$), suggesting the
proxy-based difference is an artifact of established-signal pairs
misclassified as emergent, not a real difference in emergent-signal
detection.

\begin{table}[t]
\centering
\floatconts
  {tab:emergalone}%
  {\caption{Emergent-signal recall: each disproportionality method
  versus ML, at matched candidate-set size (pre-confirmation
  evaluation, mean $\pm$ std over three seeds). Gain is the ratio
  of ML hits to method hits (seed means).}}%
  {\small
  \resizebox{\columnwidth}{!}{%
  \begin{tabular}{lccc}
  \toprule
  Method & Method recall & ML recall & Gain \\
  \midrule
  \PRR{}    & 0.0155 $\pm$ 0.0019 & 0.7663 $\pm$ 0.0230 & $49\times$ \\
  \ASH{}    & 0.0173 $\pm$ 0.0024 & 0.7692 $\pm$ 0.0223 & $44\times$ \\
  \BCPNN{}  & 0.0157 $\pm$ 0.0019 & 0.7663 $\pm$ 0.0230 & $49\times$ \\
  NB-\EBGM{}& 0.0156 $\pm$ 0.0028 & 0.7660 $\pm$ 0.0229 & $49\times$ \\
  \bottomrule
  \end{tabular}}}
\end{table}

\textbf{Does explicitly combining ML with a disproportionality
statistic improve further on ML alone?} \added{In pharmacovigilance
practice, disproportionality thresholds are the standard
first-pass screen for signal detection \citep{bate2009}, and
some deployed workflows require a threshold to be crossed before
further evaluation, so this assumption matters.}
We test it directly: every comparison uses the same matched
candidate-set size, with each method's own threshold optimized
separately on the validation set (fine-grained grid search,
0.005-step ML sweep). For each of \PRR, \ASH, \BCPNN, and
NB-\EBGM{} we test two combination strategies: a rectangular
conjunctive gate (require both scores to exceed their respective
thresholds), and a learned logistic combiner with three inputs:
$\log(1{+}\text{disprop.\ score})$ (log-transformed to compress the
heavy-tailed distribution), the ML score, and their product
(interaction term). For \PRR{} specifically we additionally test
four more: a shallow decision tree over the \PRR{} and ML scores, a
continuous post-hoc blend, a disproportionality range restriction
(excluding pairs with extreme \PRR{} to test whether small-sample
noise drives the failure), and a direct $F_{\beta=2}$-optimal
comparison between ML alone and the best achievable joint
\PRR{}+ML threshold on an identical fine grid.

\textbf{Result: no combination strategy improves on ML alone.}
Table~\ref{tab:combine} reports the matched-workload comparison for
\PRR{} (the pattern is identical for \ASH, \BCPNN, and NB-\EBGM;
full results in Appendix~\ref{app:allmethods}). ML alone achieves
the highest recall and precision of any tested strategy. The direct
$F_{\beta=2}$-optimal comparison confirms this is not a
threshold-resolution artifact: instead of fixing the candidate-set
size, we let each system choose its own best threshold to maximize
$F_{\beta=2}$. ML alone still wins ($0.642\pm0.009$ versus
$0.623\pm0.006$ for the best joint \PRR{}+ML threshold; gap
$-0.019\pm0.003$, favoring ML alone in every seed). Across all 36 strategy-method-seed
comparisons ($2$ strategies $\times$ $4$ methods $\times$ $3$
seeds $= 24$, plus $4$ \PRR-specific strategies $\times$ $3$
seeds $= 12$), ML alone has more hits (and, in the direct
comparison, a higher $F_{\beta=2}$) than every combination, in every
seed and for every method (closest on hits: shallow tree, seed 42,
7,890 vs.\ 7,891).

\begin{table}[t]
\centering
\floatconts
  {tab:combine}%
  {\caption{Combination strategies at matched candidate-set size for
  \PRR{}, pre-confirmation evaluation (pattern identical for \ASH,
  \BCPNN, NB-\EBGM; Appendix~\ref{app:allmethods}). Mean $\pm$ std
  across three seeds. ML alone achieves the highest recall and
  precision of any strategy.}}%
  {\small
  \resizebox{\columnwidth}{!}{%
  \begin{tabular}{lcc}
  \toprule
  Strategy & Recall & Precision \\
  \midrule
  \PRR{} alone        & 0.0155 $\pm$ 0.0019 & 0.0068 $\pm$ 0.0001 \\
  \textbf{ML alone}   & \textbf{0.7663 $\pm$ 0.0230} & \textbf{0.3388 $\pm$ 0.0286} \\
  \PRR{}+ML (rect.)   & 0.7422 $\pm$ 0.0207 & 0.3281 $\pm$ 0.0281 \\
  \PRR{}$\times$ML    & 0.7582 $\pm$ 0.0201 & 0.3352 $\pm$ 0.0289 \\
  Shallow tree        & 0.7540 $\pm$ 0.0137 & 0.3336 $\pm$ 0.0330 \\
  Continuous blend    & 0.7308 $\pm$ 0.0243 & 0.3229 $\pm$ 0.0255 \\
  \PRR{} range-bound  & 0.1527 $\pm$ 0.0156 & 0.0671 $\pm$ 0.0004 \\
  \bottomrule
  \end{tabular}}}
\end{table}

Section~\ref{sec:mechanism} and Appendix~\ref{app:clean} examine why.

\section{Novel-Candidate Generation}
\label{sec:novel}

The same classifier can also flag candidate signals among
unconfirmed pairs, independent of any disproportionality statistic. Applying a fixed score threshold
($>0.10$, chosen a priori) to unconfirmed pairs ($\cbl{=}0$)
yields 10,347 novel signal candidates (seed 42; 10,347--15,772
across the three seeds; \added{the exact count varies across seeds because the
calibrated score is a probability estimate and the threshold
is a fixed operating point, not an intrinsic boundary}).
 The 10,347 are the
\emph{unconfirmed} pairs among all pairs scoring above $0.10$.

We assess the candidates in two ways.

\emph{Embedding proximity.} In the 768-dimensional embedding space,
flagged candidates lie close to the confirmed-signal centroid (mean
cosine similarity $0.834$, seed 42), slightly closer than confirmed
signals themselves ($0.832$) and markedly closer than unflagged pairs
($0.817$), placing the model's novel candidates in the same
region of embedding space as known signals.

\emph{Enrichment for confirmed signals.} Among all pairs scoring
above $0.10$ (confirmed and unconfirmed combined), $41.2\%$ are
confirmed, versus $1.5\%$ of pairs scoring below that threshold
(Fisher exact odds ratio $44.8$, $p<10^{-300}$, seed 42;
$\mathrm{OR}=39.3$--$44.8$ across seeds). The model clearly ranks
genuine signals high, but the unconfirmed candidates themselves
remain unvalidated. Confirming them against later label updates or
the literature is future work.

\section{Mechanism Analysis}
\label{sec:mechanism}

Why does a classifier trained on historical confirmations
generalize to still-emerging signals? The training set includes
pairs confirmed at every stage of their reporting history, so the
model learns features of eventual confirmation -- not of long
reporting histories. Chief among these is pharmacological
plausibility from the drug and adverse-event text, available from a
pair's first report. Disproportionality, by contrast, needs report
volume to stabilize and accumulates only over time. This asymmetry
is why the classifier transfers to the emergent case.

On the test set, ML score and \PRR{} are anti-correlated
($\rho=-0.35$ to $-0.47$, $p<10^{-300}$). This reflects the
training distribution: extreme disproportionality is
dominated by small-sample noise (rare pairs with a handful of reports
and inflated ratios), not by genuine signals. Confirmed pairs sit at
moderate disproportionality, so the model learns that \emph{moderate},
not extreme, \PRR{} predicts confirmation. The model's text-derived
and demographic features carry the confirmation signal independently
of the disproportionality score, which is redundant given the other
58 tabular features (temporal pattern, demographics, rechallenge
documentation, suspect-drug polypharmacy) -- removing all 11
disproportionality features leaves accuracy unchanged
(Appendix~\ref{app:clean}). \added{The anti-correlation is a population-level pattern,
not a deterministic rule: within specific subpopulations (e.g.,
high-volume pairs with stable PRR) the relationship can weaken
or reverse.}

\added{%
\begin{figure*}[t]
\centering
\includegraphics[width=\textwidth]{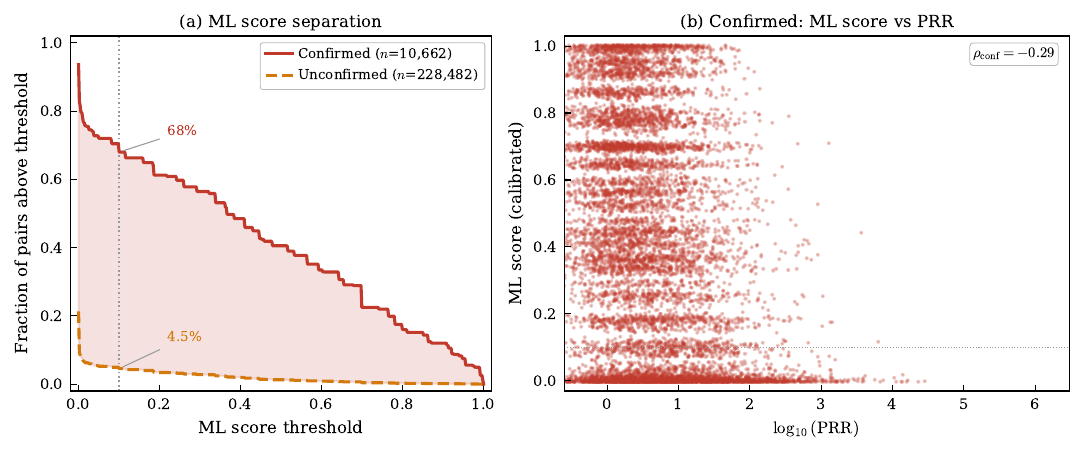}
\caption{\added{(a) Fraction of pairs scoring above each ML
threshold (survival curve). At the novel-candidate threshold
($0.10$), 68\% of confirmed pairs score above it versus 4.5\% of
unconfirmed pairs. (b) ML score versus $\log_{10}(\PRR)$ for
confirmed pairs only (seed 42). Even among confirmed pairs, ML
score and \PRR{} are negatively associated ($\rho{=}{-}0.29$):
confirmed pairs with extreme \PRR{} tend to have sparser reporting
evidence, making the model less confident.}}
\label{fig:scatter}
\end{figure*}%
}
Within the $\PRR\ge1.5$ stratum the correlation stays negative, yet
a fixed ML threshold still yields strong enrichment for confirmed
emergent signals because the ML score separates the two
subpopulations that coexist at $\PRR\ge1.5$: genuine signals
(moderate disproportionality, strong text plausibility, documented
rechallenge) and small-sample noise (extreme disproportionality,
weak plausibility). Table~\ref{tab:mechanism} shows this directly:
confirmed-emergent pairs have median $\text{EB05}_\text{ash}=5.6$
while ML-rejected noise sits nearly $4\times$ higher (median
$20.5$), with divergent embedding plausibility ($0.829$ versus
$0.817$) and rechallenge rates ($12.6\%$ versus $2.7\%$).

\textbf{Post-hoc combination coefficients.} The fitted coefficients of every
post-hoc combiner in Section~\ref{sec:emergent} show that the
disproportionality term is negative for all four methods and all
three seeds (range $-0.064$ to $-0.166$), while the ML term and the
interaction term are both positive: given the ML score, higher raw disproportionality \emph{lowers}
the chance of a true signal, consistent with instability at low
report counts (median $N_\text{pair}$ among
disproportionality-exclusive true positives: 20--23 across methods).
A retraining control confirms that this is structural, not an
input-overlap artifact: removing all 11 disproportionality features
leaves \ROC-\AUC{} at $0.921\pm0.001$ (versus $0.920\pm0.002$ with
them), and every combination with the external statistic still
underperforms ML alone in all seeds and methods
(Appendix~\ref{app:clean}).
\added{Table~\ref{tab:clean-acc-main} shows the clean-ML comparison
directly: accuracy is unchanged, and Recall@10\% improves slightly
($+0.005$) when disproportionality features are removed.}

\added{%
\begin{table}[t]
\centering
\floatconts
  {tab:clean-acc-main}%
  {\caption{\added{Retraining without disproportionality features
  (standard features, three seeds, mean $\pm$ std). Accuracy is
  unchanged; the 11 disproportionality features are redundant.}}}%
  {\small
  \resizebox{\columnwidth}{!}{%
  \begin{tabular}{lcc}
  \toprule
   & With disprop.\ features & Without (clean ML) \\
  \midrule
  \ROC-\AUC{} (calibrated) & 0.9205 $\pm$ 0.0021 & 0.9213 $\pm$ 0.0005 \\
  Recall@10\%             & 0.673 $\pm$ 0.007   & 0.678 $\pm$ 0.005 \\
  Recall@20\%             & 0.870 $\pm$ 0.005   & 0.870 $\pm$ 0.003 \\
  \bottomrule
  \end{tabular}}}
\end{table}%
}

\begin{table*}[t]
\centering
\floatconts
  {tab:mechanism}%
  {\caption{Feature medians within $\PRR{}\ge1.5$,
  by outcome (pre-confirmation evaluation, seed 42).
  Confirmed-emergent: $\cbl{=}1$, $\ley{>}2022$, ML score above
  threshold. ML-flagged non-emergent: ML score above threshold but
  not confirmed-emergent. ML-rejected: ML score below threshold. The
  three groups are representative, not an exhaustive partition.}}%
  {\begin{tabular}{lccc}
  \toprule
   & Confirmed-emergent & ML-flagged non-emergent & ML-rejected \\
  \midrule
  $n$ & 7,445 & 6,580 & 191,350 \\
  $\text{EB05}_\text{ash}$ & 5.6 & 4.7 & 20.5 \\
  $\log N_\text{event}$ & 11.2 & 11.2 & 9.3 \\
  Embed.\ plaus. & 0.829 & 0.832 & 0.817 \\
  Rechallenge (\%) & 12.6 & 11.2 & 2.7 \\
  \bottomrule
  \end{tabular}}
\end{table*}

\textbf{Gating, blending, and ML alone: a direct comparison.}
Section~\ref{sec:emergent} already reports the matched-workload
result: a conjunctive gate, a learned combiner, a shallow decision
tree, and a continuous blend all underperform ML alone, consistently
across methods and seeds. The blend is instructive: in the top-10\% list it recovers 423
confirmed pairs ML alone misses but loses 772 that ML alone
finds (net $-349$; three-seed means), pulling the ML/\PRR{}
rank correlation from $-0.35$--$-0.47$ toward $-0.14$--$+0.31$
and averaging away the conditional structure above.

Fine-tuning the base classifier on the high-\PRR{} subpopulation
($\PRR\ge5.0$, $N_\text{pair}\ge20$; 140,692 pairs) changed
Recall@20\% and Precision@10\% by within $\pm0.008$ with
inconsistent sign across three seeds: further training on this hard
stratum does not help.

\section{Signal Overlap and Complementarity}
\label{sec:overlap}

On the prospective test set, ML and three disproportionality methods
(\ASH, NB-\EBGM, \BCPNN) produce nearly disjoint top-10\% ranked
lists (Jaccard similarity $0.002$--$0.006$ across seeds between ML and any of the
three, versus $0.722$--$0.844$ among the three themselves),
confirming that the two families rank genuinely different pairs. In the top-10\%
ranked prospective lists, the ML list contains 8,306 confirmed
signals absent from the union of the \ASH, NB-\EBGM{} and \BCPNN{}
lists, versus only 136 in the reverse direction -- a $61\times$
asymmetry (seed 42; $54$--$61\times$ across seeds). On the
773 fair positives of the fair-cutoff evaluation
(Section~\ref{sec:model}; standard untruncated runs, three seeds), ML Recall@10\% is
$72.8\%\pm2.1$ versus $74.5\%\pm2.0$ for the union of the ML and
\PRR{} top-10\% lists, a modest gain of $+1.7$ to $+1.8$ pp in every
seed, likely from pairs where high report volume compensates for
weak pharmacological plausibility. In the standard (untruncated)
test set, 92--93\% of
disproportionality-exclusive true positives are recently confirmed
(label year $>2022$), against 99.8--99.9\% in the pre-confirmation
test set, where nearly all test positives are recent by construction
(seed 42); this is consistent with the measurement-timing confound,
not evidence of ML performing worse on recent pairs.

\textbf{Complementarity versus combination.}
\PRR{} and ML flag different pairs, but requiring agreement between
them (Section~\ref{sec:emergent}) does not improve recall at matched
workload because the recall lost by excluding ML-only pairs
outweighs the complementary information gained. The \PRR-exclusive
pairs are best kept as a secondary, lower-precision list
(about 1.2--1.4\%; seed 42) for reviewers with spare capacity,
not folded into the primary ranking.

\section{Discussion}
\label{sec:discussion}

Despite the conditional enrichment documented in
Section~\ref{sec:mechanism}, no combination strategy improves on ML
alone (Section~\ref{sec:emergent}), and the retraining control
(Appendix~\ref{app:clean}) confirms this is not explained by
feature overlap. Repeating the control on pre-confirmation features
remains future work.

\textbf{Deployment.} In production, each pair is scored when it
first appears, possibly with a single report. The embedding branch
-- pharmacological plausibility from drug and adverse-event names
-- is available immediately, independent of report volume
(Section~\ref{sec:mechanism}). Both evaluation concerns
raised in this paper (emergent-proxy contamination,
post-confirmation noise) are retrospective artifacts that do not
arise in deployment, where pairs are scored before confirmation.

\added{The confirmed pairs the model does not rank in the top
decile (roughly $1{-}\text{Recall@10\%}$ of test positives) have
moderate $N_\text{pair}$ (median 15--22) and span all \PRR{}
bands, making them indistinguishable from noise pairs at the same
levels by any method.\footnote{Embedding plausibility shows a small
but consistent separation between missed true positives and noise
(Cohen's $d{=}0.34$, controlled for $N_\text{pair}$ and \PRR),
suggesting it could serve as a secondary rescue signal for
reviewer triage; we leave this to future work.}
They are expected to be flagged as their
reporting evidence accumulates over subsequent quarters.}

\textbf{Limitations.}
First, the $N_\text{pair}\ge10$ threshold excludes pairs with fewer
than 10 pre-confirmation reports (24.6\% of the Standard test
positives). Our emergent-signal results therefore apply to pairs
with at least 10 reports before confirmation. At
$N_\text{pair}\ge1$ the primary findings still hold
(Section~\ref{sec:preconfirm}), but the sparser pairs remain less
well characterized.

Second, \FAERS{} contains no ground-truth ``emergent signal'' label, so any
retrospective evaluation must use a proxy. Ours ($\ley>2022$) is
heavily contaminated: 69.2\% of the 1,914 proxy pairs with a
determinable DailyMed first-appearance year were established signals
(Section~\ref{sec:emergent}). The DailyMed-corrected results on 589
verified pairs are more reliable but cover a smaller population; the
proxy-based results (Table~\ref{tab:emergalone}) should be read in
light of this contamination rate.

Third, deduplication is by case identifier, so independent
reports of the same real-world event by different marketing
authorization holders (cross-manufacturer duplicates) may persist;
this affects all \FAERS{} studies equally and would inflate
$N_\text{pair}$ for widely co-marketed drugs.
Fourth, we verify detection against independently obtained ground
truth (FDA label confirmation, DailyMed label-version history) but
do not evaluate reviewer decisions, clinical actionability, or
patient-safety outcomes in a live deployment setting.

\section{Conclusion}

Post-confirmation report accumulation plausibly distorts ML
features and disproportionality scores in opposite directions.
Computing features exclusively from pre-confirmation reports
removes this source of noise and yields a model at least as
accurate as one trained on standard features (\ROC-\AUC{} $0.931$
vs.\ $0.926$ on shared test pairs; Section~\ref{sec:preconfirm}),
with a consistent improvement in Recall@10\%
($+0.045\pm0.016$), the metric that governs how many genuine
signals an analyst recovers at a fixed review budget.

Under this evaluation, the model detects emerging signals at
$27$--$33\times$ the recall of four disproportionality methods at
matched workload on verified ground truth, and $44$--$49\times$ on
the broader proxy population
(Section~\ref{sec:emergent}). No combination of the ML score with
a disproportionality statistic improves on the ML score alone, and
this holds even when the disproportionality features are removed
from the model's inputs entirely
(Section~\ref{sec:mechanism}, Appendix~\ref{app:clean}).
More broadly, any ML system whose training features include a
classical statistic has already had the opportunity to extract
whatever that statistic offers; post-hoc combination then
competes with what joint training already learned, and in our
setting it consistently loses.

Pre-confirmation evaluation should be the default for any \FAERS{}
ML study that claims to measure prospective detection performance.
The same classifier flags novel signal candidates among unconfirmed
pairs, whose validation is future work, \added{alongside repeating the clean-ML control on
pre-confirmation features (verifying that the disproportionality
redundancy holds when features are truncated), extending to
additional temporal cutoff windows (varying the train/val/test
boundary years), decomposing individual predictions into
per-branch contributions, and exploring alternative MedDRA
hierarchy levels (HLT, SMQ groupings) for signal aggregation.}


\clearpage
\appendix
\section{Full Matched-Workload Results, All Four Methods}
\label{app:allmethods}

Tables~\ref{tab:app-ash}--\ref{tab:app-nbebgm} report the
matched-workload comparison for \ASH, \BCPNN{} and NB-\EBGM; the
\PRR{} comparison is in Table~\ref{tab:combine} of the main text.
The pattern is identical across all four methods: ML alone achieves
the highest recall and precision.

\begin{table}[H]
\centering
\floatconts
  {tab:app-ash}%
  {\caption{\ASH{} matched-workload comparison, pre-confirmation
  evaluation. Mean $\pm$ std across three seeds.}}%
  {\small
  \resizebox{\columnwidth}{!}{%
  \begin{tabular}{lcc}
  \toprule
  Strategy & Recall & Precision \\
  \midrule
  \ASH{} alone      & 0.0173 $\pm$ 0.0024 & 0.0075 $\pm$ 0.0003 \\
  \textbf{ML alone} & \textbf{0.7692 $\pm$ 0.0223} & \textbf{0.3365 $\pm$ 0.0287} \\
  \ASH{}+ML (rect.) & 0.7528 $\pm$ 0.0209 & 0.3293 $\pm$ 0.0282 \\
  \ASH{}$\times$ML  & 0.7575 $\pm$ 0.0212 & 0.3314 $\pm$ 0.0281 \\
  \bottomrule
  \end{tabular}}}
\end{table}

\begin{table}[H]
\centering
\floatconts
  {tab:app-bcpnn}%
  {\caption{\BCPNN{} matched-workload comparison, pre-confirmation
  evaluation. Mean $\pm$ std across three seeds.}}%
  {\small
  \resizebox{\columnwidth}{!}{%
  \begin{tabular}{lcc}
  \toprule
  Strategy & Recall & Precision \\
  \midrule
  \BCPNN{} alone      & 0.0157 $\pm$ 0.0019 & 0.0069 $\pm$ 0.0001 \\
  \textbf{ML alone}   & \textbf{0.7663 $\pm$ 0.0230} & \textbf{0.3388 $\pm$ 0.0286} \\
  \BCPNN{}+ML (rect.) & 0.7420 $\pm$ 0.0207 & 0.3281 $\pm$ 0.0281 \\
  \BCPNN{}$\times$ML  & 0.7517 $\pm$ 0.0221 & 0.3323 $\pm$ 0.0277 \\
  \bottomrule
  \end{tabular}}}
\end{table}

\begin{table}[H]
\centering
\floatconts
  {tab:app-nbebgm}%
  {\caption{NB-\EBGM{} matched-workload comparison, pre-confirmation
  evaluation. Mean $\pm$ std across three seeds.}}%
  {\small
  \resizebox{\columnwidth}{!}{%
  \begin{tabular}{lcc}
  \toprule
  Strategy & Recall & Precision \\
  \midrule
  NB-\EBGM{} alone      & 0.0156 $\pm$ 0.0028 & 0.0068 $\pm$ 0.0005 \\
  \textbf{ML alone}     & \textbf{0.7660 $\pm$ 0.0229} & \textbf{0.3390 $\pm$ 0.0286} \\
  NB-\EBGM{}+ML (rect.) & 0.7428 $\pm$ 0.0208 & 0.3287 $\pm$ 0.0281 \\
  NB-\EBGM{}$\times$ML  & 0.7596 $\pm$ 0.0197 & 0.3362 $\pm$ 0.0293 \\
  \bottomrule
  \end{tabular}}}
\end{table}

\section{Training-Strategy Ablations}
\label{app:training}

We tested whether a positive-unlabeled (PU) framing improves on
the closed-world cross-entropy objective used throughout this paper.

\emph{Protocol.} Both checks use the temporal split of
Section~\ref{sec:model} (train $\le2019$, validation 2020, test
2021--2025) and seeds 42, 123 and 2025. The logistic-regression
comparison is the pipeline's \textsc{lr\_pu} versus
\textsc{lr\_std} (run on both the standard and the
pre-confirmation datasets): \textsc{lr\_std} treats every
unconfirmed pair as a negative, and \textsc{lr\_pu} trains on the
confirmed pairs against sampled unconfirmed pairs. The
label-scarcity sweep uses the standard (untruncated) dataset and a
300{,}000-pair equal-per-year stratified subsample (about 19{,}000
confirmed training pairs). A random fraction (100, 50, 25, 10, 5
and 1\%) of the confirmed training pairs keeps its label and the
rest are relabeled as unconfirmed; validation and test sets are
untouched. The neural model is trained either with closed-world
cross-entropy (CE-closed) or with a PU objective that samples
unconfirmed pairs at a 5:1 ratio, and evaluated by \ROC-\AUC{} and
Precision@10\% on the unchanged test set.

At the logistic-regression level, PU changed \ROC-\AUC{} by
$+0.0001$ to $+0.0002$ on standard features and by about
$-0.00003$ ($|\Delta|<0.0001$) on pre-confirmation features (three
seeds): no benefit. In the label-scarcity sweep, CE-closed beat the
PU variant at every retained-label fraction of 10\% or more; the PU
variant won only at $\le5\%$ (by $+0.0005$ to $+0.0045$ \ROC-\AUC{}
and $+0.020$ to $+0.021$ Precision@10\% across seeds). We make no
claim about non-negative PU risk estimation \citep{kiryo2017}, for
which we have no validated result.

In short, for this problem the
closed-world assumption is not measurably harmed by the known
contamination of unconfirmed pairs with true-but-not-yet-labeled
signals, plausibly because the contamination rate (4.5\% of the
test set is eventually confirmed) is low enough that the standard
cross-entropy objective tolerates it without requiring a PU
correction.

\section{Reproducibility Details}
\label{app:repro}

All pre-confirmation results come from three runs (seeds 42, 123,
2025) on one build of the truncated dataset, derived from the
Standard dataset. SHA-256 of the truncated dataset
(1,792,863,470 bytes):
\begin{flushleft}\small\ttfamily
b20077f4d6d0dd6025b57b10db50111\\
2e2faaff12e8f9d37f1fcc1a01804a2ff
\end{flushleft}
SHA-256 of the Standard dataset:
\begin{flushleft}\small\ttfamily
8ac9229ac5cdd7e1159404eb9e81e02\\
9503635dfb3db5ea6ef787eebf57650b5
\end{flushleft}
Runs used \texttt{PYTHONHASHSEED} set to the seed,
\texttt{TF\_DETERMINISTIC\_OPS=1} and the CPU; repeated runs on the
same data are bit-identical. Library versions used for these runs:
Python 3.11.15, numpy 1.26.4, pandas 3.0.3, scikit-learn 1.9.0,
scipy 1.17.1, sentence-transformers 5.6.0, shap 0.51.0,
tensorflow 2.15.1 (CPU; Metal plugin installed but disabled),
torch 2.13.0, macOS 26.7.1. SHA-256 of the pipeline source that
produced the pre-confirmation runs:
\begin{flushleft}\small\ttfamily
915165a6085b41970d4b0287391f3715\\
b287ff7ab2ccca9469df220c77b540e1
\end{flushleft}

\section{Matched-Split Details}
\label{app:matched}

At $N_\text{pair}\ge1$ (seed 42; train $\le2021$, validation 2022,
test 2023--2025) the untruncated and pre-confirmation test sets
differ for two reasons. First, some confirmed pairs have zero
pre-confirmation reports ($N_\text{pair}{=}0$ after truncation) and
are excluded by the $N_\text{pair}\ge1$ filter; this happens when
$\ley$ is a reissued-label date that postdates the pair's true
confirmation year, causing all reports to fall after truncation
(2,339 pairs, 22\% of the untruncated test positives). Second, the
per-year stratified sampler produces a different random draw on
slightly different input (the 2023 stratum). Of the two test sets,
245,773 pairs (7,281 positives) are shared with identical labels.
Calibrated scores on these shared pairs: \ROC-\AUC{} $0.914$
(untruncated) versus $0.933$ (pre-confirmation), Recall@10\%
$0.710$ versus $0.772$, Recall@20\% $0.867$ versus $0.901$.

\section{Retraining Without Disproportionality Features}
\label{app:clean}

To test whether combination fails because disproportionality
statistics are already model inputs, we retrained the classifier
without any of them: standard (untruncated) features, the same
architecture and hyperparameters, three seeds (42, 123, 2025),
\texttt{--no-disprop-features}, which removes the 11
disproportionality features from the tabular branch. Removal leaves
accuracy unchanged (Table~\ref{tab:clean-acc}), and ML alone has more
hits than every combination in every seed and for every method
(Tables~\ref{tab:clean-prr} and~\ref{tab:clean-hits}; closest: shallow
tree, seed 42, 10,127 vs.\ 10,158 hits). $F_{\beta=2}$: ML alone
$0.632\pm0.007$ versus joint \PRR+ML $0.614\pm0.006$ (gap
$-0.018\pm0.001$, negative in every seed). The combiner's
disproportionality coefficient is negative in all 12 fits ($-0.060$ to
$-0.157$), the ML and interaction coefficients positive.

\begin{table}[H]
\centering
\floatconts
  {tab:clean-acc}%
  {\caption{Standard features, three seeds (mean $\pm$ std): the
  model with and without disproportionality features.}}%
  {\small
  \resizebox{\columnwidth}{!}{%
  \begin{tabular}{lcc}
  \toprule
   & With disprop.\ features & Without (clean ML) \\
  \midrule
  \ROC-\AUC{} (calibrated) & 0.9205 $\pm$ 0.0021 & 0.9213 $\pm$ 0.0005 \\
  Recall@10\%             & 0.673 $\pm$ 0.007   & 0.678 $\pm$ 0.005 \\
  Recall@20\%             & 0.870 $\pm$ 0.005   & 0.870 $\pm$ 0.003 \\
  \bottomrule
  \end{tabular}}}
\end{table}

\begin{table}[H]
\centering
\floatconts
  {tab:clean-prr}%
  {\caption{Clean ML, matched candidate-set size, \PRR{} block:
  recall / precision (mean $\pm$ std over three seeds).}}%
  {\small
  \resizebox{\columnwidth}{!}{%
  \begin{tabular}{lcc}
  \toprule
  Strategy & Recall & Precision \\
  \midrule
  \textbf{ML alone}  & \textbf{0.7642 $\pm$ 0.0073} & \textbf{0.3278 $\pm$ 0.0015} \\
  \PRR{}+ML (rect.)  & 0.7493 $\pm$ 0.0057 & 0.3215 $\pm$ 0.0021 \\
  \PRR{}$\times$ML   & 0.7552 $\pm$ 0.0086 & 0.3240 $\pm$ 0.0009 \\
  Shallow tree        & 0.7567 $\pm$ 0.0039 & 0.3246 $\pm$ 0.0033 \\
  Continuous blend    & 0.7394 $\pm$ 0.0108 & 0.3172 $\pm$ 0.0002 \\
  \PRR{} range-bound  & 0.1957 $\pm$ 0.0028 & 0.0839 \\
  \PRR{} alone        & 0.0253 $\pm$ 0.0003 & 0.0108 \\
  \bottomrule
  \end{tabular}}}
\end{table}

\begin{table}[H]
\centering
\floatconts
  {tab:clean-hits}%
  {\caption{Clean ML, matched candidate-set size: hits per seed
  (42 / 123 / 2025) for ML alone and the two combinations run for all
  four methods.}}%
  {\small
  \resizebox{\columnwidth}{!}{%
  \begin{tabular}{lccc}
  \toprule
  Method & ML alone & Method+ML (rect.) & Method$\times$ML \\
  \midrule
  \PRR{}     & 10,158 / 10,332 / 10,168 & 9,974 / 10,109 / 9,980 & 10,043 / 10,231 / 10,024 \\
  \ASH{}     & 10,189 / 10,355 / 9,954  & 10,050 / 10,186 / 9,796 & 10,024 / 10,212 / 9,836 \\
  \BCPNN{}   & 10,158 / 10,332 / 10,168 & 9,974 / 10,109 / 9,980 & 9,917 / 10,129 / 9,883 \\
  NB-\EBGM{} & 10,156 / 10,328 / 9,935  & 9,980 / 10,111 / 9,729 & 10,049 / 10,236 / 9,830 \\
  \bottomrule
  \end{tabular}}}
\end{table}

\clearpage
\bibliography{ml_sd_pv_chil}

\end{document}